\documentclass[conference]{IEEEtran}
\IEEEoverridecommandlockouts

\usepackage[nocompress]{cite}
\usepackage{amsmath,amssymb,amsfonts}
\usepackage{algorithmic}
\usepackage[caption=false,font=footnotesize]{subfig}
\usepackage{graphicx}
\usepackage{textcomp}
\usepackage{xcolor}
\IfFileExists{jabbrv.sty}{\usepackage{jabbrv}}{}
\def\BibTeX{{\rm B\kern-.05em{\sc i\kern-.025em b}\kern-.08em
    T\kern-.1667em\lower.7ex\hbox{E}\kern-.125emX}}

\newif\iflabhighlight
\labhighlightfalse
\definecolor{requiredlab}{RGB}{255,237,113}
\definecolor{otherlab}{RGB}{172,234,245}
\makeatletter
\def\requiredlabkeys{lee2006gesture,jeong2022competition,yu2019weighted,zhao2020diagnosis,lee2021decoding,ahn2023multiscale,lee2023voicereconstruction,kim2021fregan,lee2022hierspeech,lee2025hierspeechpp,choi2023diffhiervc,choi2024dddmvc}
\def\otherlabkeys{lee2025towards}
\newcommand{\labcheckkeys}[2]{%
  \@for\labkey:=#1\do{%
    \ifcsname b@\labkey\endcsname
      \edef\labcandidate{\csname b@\labkey\endcsname}%
      \ifx\labcandidate\labtarget\def\labcolor{#2}\fi
    \fi}}
\newcommand{\labnumber}[2]{%
  \begingroup
  \iflabhighlight
    \edef\labtarget{#1}\let\labcolor\@empty
    \labcheckkeys{\requiredlabkeys}{requiredlab}%
    \labcheckkeys{\otherlabkeys}{otherlab}%
    \ifx\labcolor\@empty #2\else
      \setlength{\fboxsep}{0.5pt}\colorbox{\labcolor}{\strut #2}%
    \fi
  \else #2\fi
  \endgroup}

\renewcommand{\@biblabel}[1]{\labnumber{#1}{[#1]}}
\makeatother

\begin{document}
\bstctlcite{BSTcontrol}

\title{Toward Robust EEG-Based Speech Detection Using Vowel-Specific Temporal and Spectral Features\\
\thanks{This work was partly supported by the Institute of Information \& Communications Technology Planning \& Evaluation (IITP) grant funded by the Korea government (MSIT) (No. RS-2019-II190079, Artificial Intelligence Graduate School Program (Korea University)) and the National Research Foundation of Korea (NRF) grant funded by the Korea government (MSIT) (No. RS-2026-25608054, Development of Agentic Brain-To-Speech Technology Based on a Neural Foundation Model).}
}

\author{\IEEEauthorblockN{Seung-Han Kim}
\IEEEauthorblockA{\textit{Dept. of Artificial Intelligence} \\
\textit{Korea University}\\
Seoul, Republic of Korea \\
s\_h\_kim@korea.ac.kr}
\and
\IEEEauthorblockN{Seo-Hyun Lee}
\IEEEauthorblockA{\textit{Dept. of Artificial Intelligence} \\
\textit{Korea University}\\
Seoul, Republic of Korea \\
seohyunlee@korea.ac.kr}
}

\maketitle

\begin{abstract}
Conventional automatic speech recognition systems suffer substantial performance degradation in noisy environments or under impaired speech conditions and are inapplicable to individuals unable to vocalize. Electroencephalogram (EEG)-based speech decoding offers a promising alternative; however, in phoneme-level tasks, difficulty in localizing phoneme onset and variability in phoneme duration destabilize signal alignment, making time-axis-sensitive representations vulnerable. We compared temporal-domain EEG representations with spectral representations based on mel-frequency cepstral coefficients for detecting the presence of vowels during whispered speech tasks and assessed their stability under practical low-channel settings with limited spatial information. Spectral-domain features generally outperformed temporal-domain features for most vowels and maintained stable vowel detection performance as the number of EEG channels decreased. These findings suggest that spectral representations are practical for EEG-based vowel detection and support their potential for robust and accessible neural communication for individuals who have lost, or are progressively losing, the ability to speak.
\end{abstract}


\section{INTRODUCTION}
Speech impairments due to neurodegenerative disorders, brain injuries, or motor disabilities reduce quality of life and motivate alternative communication. Human--machine interaction has been explored through gestures and neural activity via brain--computer interfaces\cite{lee2006gesture, jeong2022competition}. The vulnerability of automatic speech recognition to noise and impaired speech motivates non-invasive electroencephalogram (EEG)-based speech decoding\cite{5743652,Tobin24}.

\begin{figure*}[!t]
    \centering
    \includegraphics[width=0.95\linewidth]{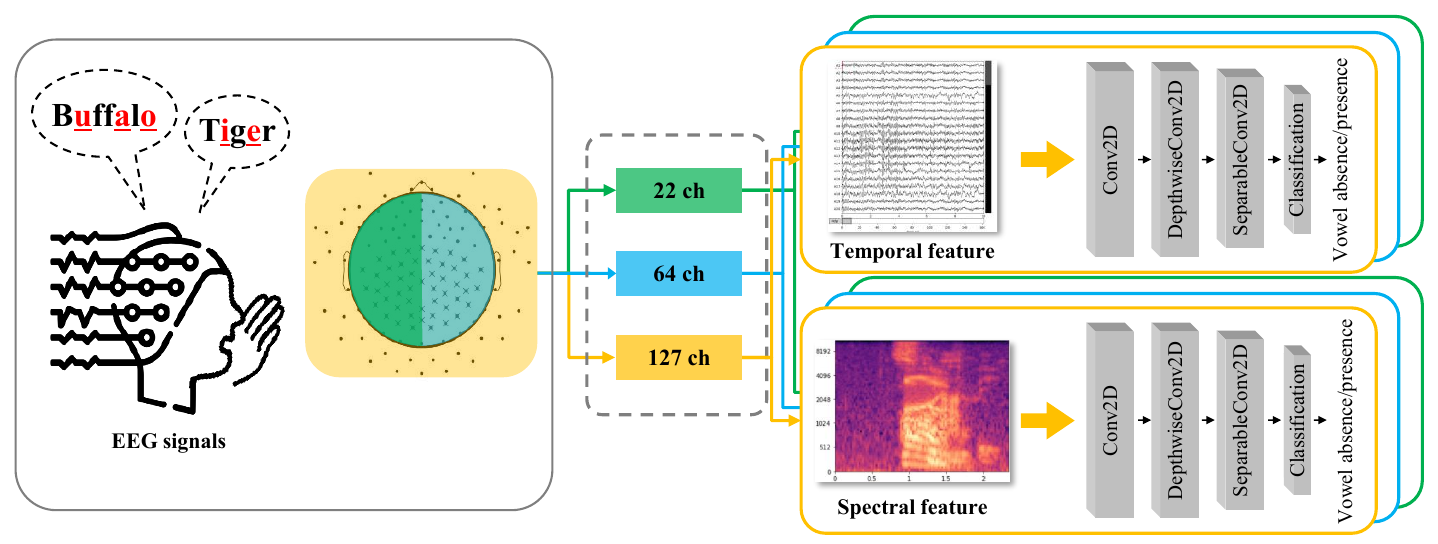}
    \caption{EEG-based vowel detection framework with temporal and spectral feature pipelines across channel configurations.}
    \label{fig:placeholder}
\end{figure*}

Neural representations support disorder identification using functional magnetic resonance imaging\cite{yu2019weighted,zhao2020diagnosis}. EEG studies have examined overt and whispered speech and spectral and multiscale features for imagery decoding\cite{Sanders2025,lee2021decoding,ahn2023multiscale}. EEG's non-invasiveness, low cost, and high temporal resolution favor phoneme-level analysis, but timing variability and distributed neural cues motivate features less sensitive to misalignment and noise\cite{Rabbani2024}.

Toward continuous EEG-based communication, prior work has explored voice reconstruction from imagined-speech EEG; audio synthesis research has addressed frequency consistency\cite{lee2023voicereconstruction, kim2021fregan}. Mel-frequency cepstral coefficients (MFCC) are established speech recognition features, while hierarchical synthesis links linguistic and acoustic representations\cite{Davis1980, lee2022hierspeech,lee2025hierspeechpp}. Vowels provide syllabic and speech-content cues, but their EEG signatures are subtle and boundaries blurred by phonetic context\cite{Ferguson2002,Chengaiyan2020,Cole2010}.

As a step toward language reconstruction and personalized speech generation, we compared temporal and MFCC-based EEG features for vowel presence detection in whispered words across 127-, 64-, and approximately 22-channel configurations to assess robustness\cite{choi2024dddmvc,lee2025towards}.

\section{METHODS}
Fig.~\ref{fig:placeholder} illustrates the proposed vowel detection framework using temporal and spectral EEG features across different channel configurations.

\subsection{Dataset Description}
\label{subsec:dataset}
We used a speech-related EEG dataset comprising recordings from 17 participants performing 20 word speech tasks, acquired using 128 EEG channels at 1,000 Hz, of which 127 channels were used for analysis \cite{lee2025towards}. Each participant completed two recording days, yielding 800 trials, and this study used the whispered-speech condition. The vowel occurrence rates were 70 \%, 75 \%, 25 \%, 55 \%, and 20 \% for /a/, /e/, /i/, /o/, and /u/, respectively. The study was approved by the Institutional Review Board of the authors' institution, and all participants provided informed consent.

\subsection{Feature Extraction}
Let the preprocessed EEG data be represented as $X \in \mathbb{R}^{C \times T}$ where $C$ denotes the number of channels and $T$ the number of time samples. We considered two complementary feature representations: a temporal feature and MFCC as a spectral feature.

\subsubsection{Temporal-domain Feature}
Preprocessed EEG data were used as a baseline, where the multi-channel signals are directly input to the model without additional transformation. This representation fully preserves the fine-grained temporal structure of neural activity but does not explicitly capture frequency- or perception-related patterns.

\subsubsection{Spectral Feature}
In the spectral domain, we extracted MFCC, a perceptually motivated feature developed initially for speech processing and adapted here to EEG. Given a signal $x(t)$, we first compute its power spectrum $|X(f)|^2$ via the Fourier transform and apply a mel-scaled filterbank $H_m(f)$\cite{Davis1980}. The mel spectral energies are defined as:
\begin{displaymath}
E_m = \sum_{f} |X(f)|^2 H_m(f), \quad m=1,\dots,M,
\end{displaymath}
where $M$ is the number of mel filters. Taking the discrete cosine transform of the log energies yields the cepstral coefficients:
\begin{displaymath}
c_k =
\sum_{m=1}^{M}
\log(E_m)
\cos\left[
\frac{\pi k}{M}\left(m-\frac{1}{2}\right)
\right],
\quad k=1,\dots,K
\end{displaymath}
where $K$ is the number of retained coefficients. Applying this procedure to each EEG channel produces $F_{\text{MFCC}} \in \mathbb{R}^{C \times K \times T'}$, with $T'$ the number of time frames. Unlike temporal features, spectral features compress the spectral envelope into perceptually meaningful bands, thereby highlighting frequency-domain patterns that complement temporal features and have shown robustness across EEG-based tasks.

\subsection{Channel Reduction}
To examine the robustness of vowel detection under more practical recording constraints, we conducted experiments with three different electrode configurations. First, we used the complete 127-channel montage based on the BrainProducts/EasyCap system following the 10–5 (10–10 expansion) layout, which provides dense spatial coverage of cortical activity\cite{Oostenveld2001}. Second, we evaluated a reduced 64-channel configuration corresponding to the standard 10–10 electrode set, representing a commonly used balance between coverage and practicality\cite{Chatrian1985}. Finally, following prior work on the neural basis of language processing, we defined a localized subset emphasizing frontal and temporo-parietal electrodes overlying language-related cortical regions\cite{Friederici2011}. This subset included approximately 22 electrodes spanning frontal sites (e.g., F3, F5, FC3, FC5, FT7, and AF7) and temporo-parietal sites (e.g., T7, TP7, CP5, P7, PO7, and CP3), providing scalp coverage over regions associated with speech production and comprehension while reducing the overall sensor count. By comparing performance across these three montages, we assessed the trade-off between decoding accuracy and system practicality in both high-density and clinically feasible setups.

\subsection{Model Architecture}
We adopted the EEGNet architecture as a baseline for vowel detection from EEG\cite{Lawhern18}. EEGNet is a compact convolutional neural network composed of a series of temporal–spatial convolution, depthwise filtering, separable convolution, and fully connected layers, designed to efficiently capture neural dynamics in EEG-based brain-computer interface tasks.

Two types of inputs were provided to the convolutional layers: temporal-domain and spectral-domain features. In the temporal condition, each sample was formatted as a two-dimensional map where the vertical axis represented EEG channels and the horizontal axis represented temporal samples, with a single input channel. In the spectral condition, each sample was represented as $F_{\mathrm{MFCC}} \in \mathbb{R}^{C \times K \times T'}$. The EEG channels formed the spatial dimension, temporal frames formed the temporal dimension, and the MFCC coefficients were provided as feature maps to the network. Within EEGNet, convolutional layers jointly extract temporal oscillatory dynamics, frequency-specific spectral patterns, and spatial correlations across electrodes, integrating these cues into compact spatio–temporal–spectral representations that capture vowel-related neural activity. The resulting feature maps are flattened and passed through fully connected layers, with a sigmoid activation at the output node to perform binary classification, indicating whether a vowel is present in the whispered EEG.

EEG trials from all participants were pooled, and performance was evaluated using trial-level 10-fold cross-validation. Each fold was independently trained using the Adam optimizer with a binary cross-entropy loss function, and the resulting metrics were averaged across folds. Evaluation was conducted using accuracy, F1-score, and area under the receiver operating characteristic curve (AUC). Accuracy provides a general measure of overall correctness, while F1-score and AUC complement it by accounting for the class imbalance in vowel distribution described in Section~\ref{subsec:dataset}. To assess statistical significance, we performed both analysis of variance (ANOVA) and pairwise t-tests across vowels, feature types, and channel configurations.

\begin{figure}[!t]
    \centering
    \includegraphics[width=\columnwidth]{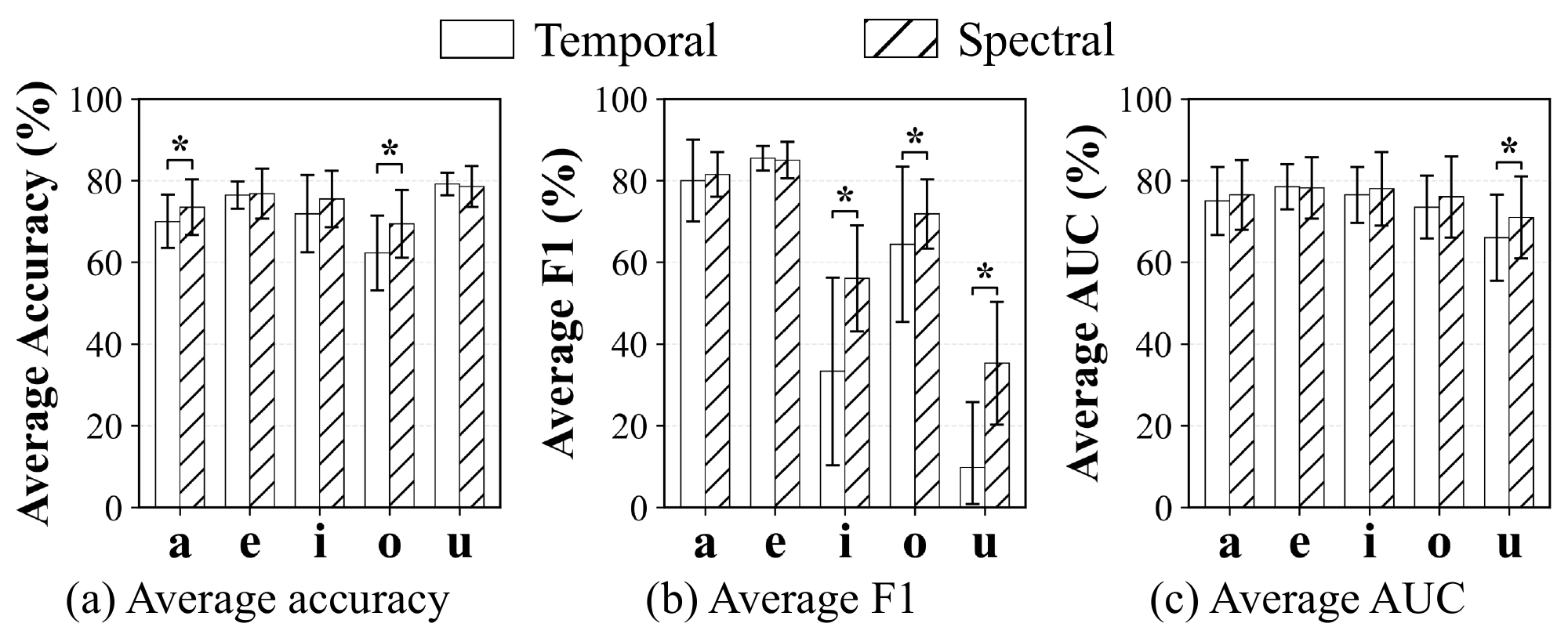}
    \caption{Performance comparison between temporal and spectral features across 127 EEG channels. * indicates a statistically significant difference ($p < 0.05$).}
    \label{fig:127_comparisons}
\end{figure}

\begin{figure}[!tb]
    \centering
    \includegraphics[width=\linewidth]{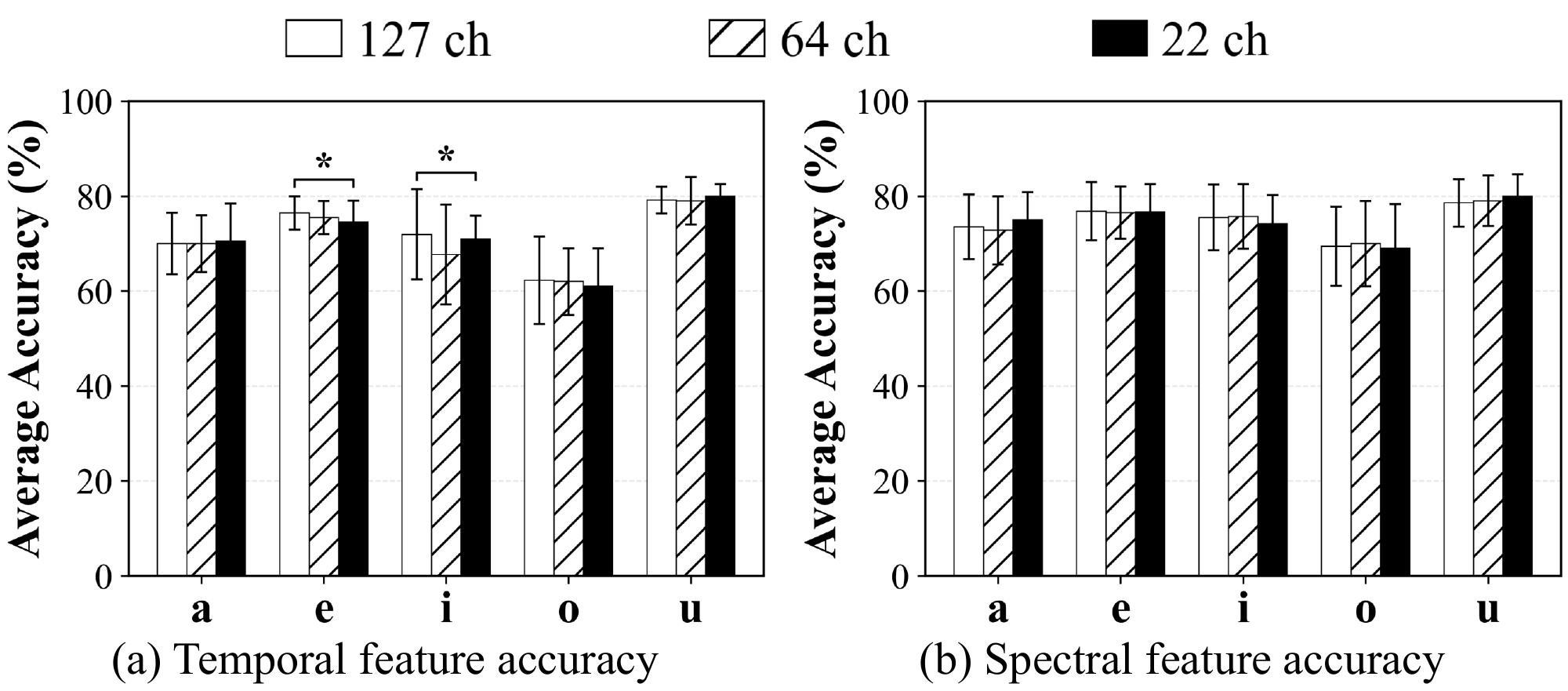}
    \caption{Temporal and spectral feature accuracy with 127, 64, and 22 channels. * indicates a statistically significant difference ($p < 0.05$).}
    \label{fig:channel_comparisons}
\end{figure}

\section{RESULTS AND DISCUSSION}

\subsection{Vowel Detection Performance}

As shown in Fig.~\ref{fig:127_comparisons}, the overall classification performance exhibited consistent but distinct tendencies across vowels. In terms of accuracy, the vowel /u/ achieved the highest scores, reaching 79.15 \% with temporal features and 78.57 \% with spectral features. /e/ and /i/ followed closely, while /o/ showed the lowest accuracy at 62.28 \% and 69.40 \% for temporal and spectral features, respectively. When comparing F1-scores, however, /u/ and /i/, despite their relatively high accuracies, displayed considerable reductions, with /u/ dropping to 9.79 \% for temporal and 35.29 \% for spectral features, and /i/ decreasing to 33.31 \% and 56.06 \%. In contrast, /a/ and /e/ maintained stable performance, both exceeding 80 \% in F1 for both feature types. The AUC values showed moderate variation: /e/ and /i/ recorded the highest discriminability above 76 \%, while /u/ again showed the lowest at around 66 \% for temporal and 71 \% for spectral features.

\begin{figure}[!t]
    \centering
    \includegraphics[width=0.96\columnwidth]{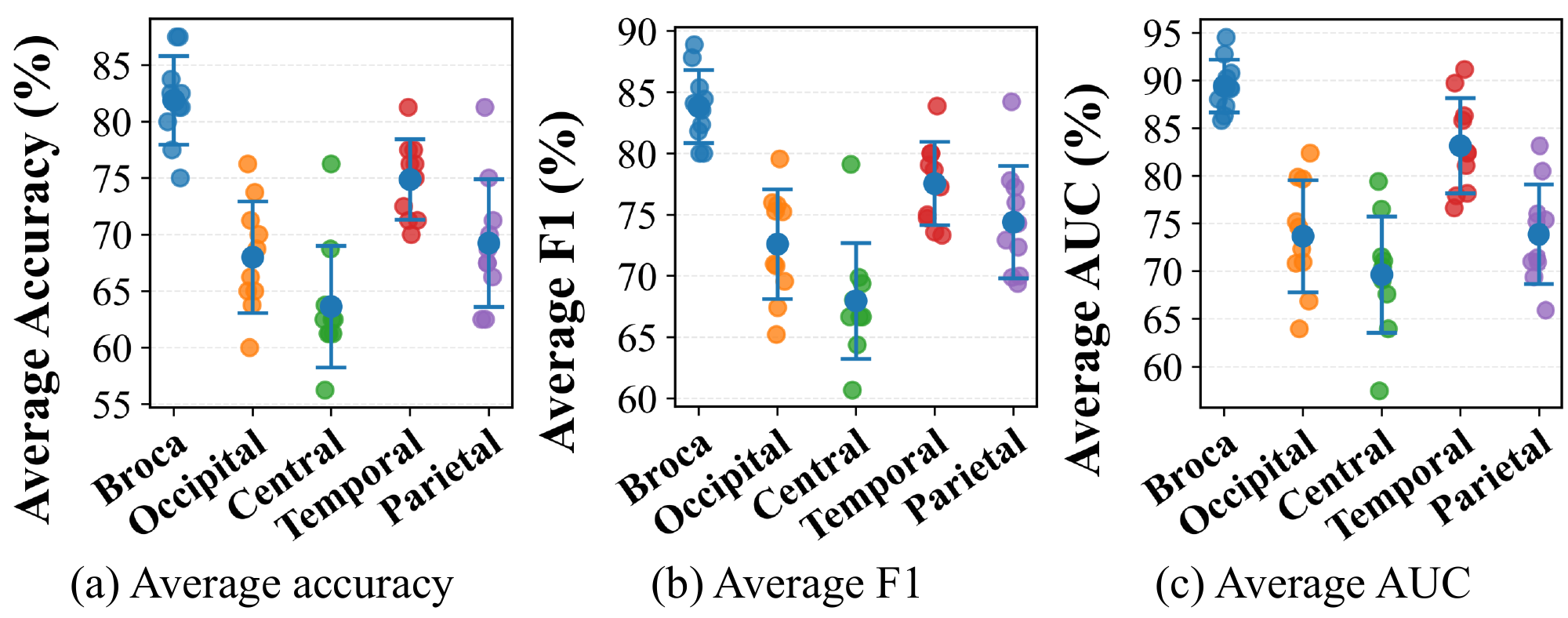}
    \caption{Region-wise comparison of equal-sized electrode subsets in terms of accuracy, F1-score, and AUC.}
    \label{fig:region_comparison}
\end{figure}

The ANOVA results for vowel-wise comparison confirmed that these differences were statistically significant across all three metrics. Both temporal and spectral features showed vowel-dependent variation in accuracy, F1, and AUC, with all corresponding $p$-values below 0.001, except for the spectral AUC, which displayed a slightly weaker but still significant effect with a $p$-value of 0.0013. These outcomes indicate that vowel identity consistently influenced decoding performance regardless of feature representation. These differences may be induced from class imbalance or uneven variability in EEG samples among vowels, which could have influenced model generalization and precision–recall balance. Neuroimaging evidence further suggests that vowels are represented differently within the auditory cortex, with spatial patterns of activation reflecting their acoustic relationships\cite{Fisher2018}. Further research using balanced datasets and controlled sampling will be needed to distinguish data-driven effects from genuine neural distinctiveness among vowel categories. Overall, our findings demonstrate the potential to detect vowel activity even within short utterances embedded in noisy EEG signals.

\subsection{Feature-wise Performance Comparison}

As illustrated in Fig.~\ref{fig:127_comparisons}, the spectral representation generally outperformed temporal features in whispered vowel detection. In terms of accuracy, spectral features achieved higher scores across most vowels, with a notable improvement for /o/ (62.28 \% $\rightarrow$ 69.40 \%). Similarly, spectral features yielded stronger F1-scores, indicating more reliable detection under limited data. For example, the F1-score increased from 33.31 \% to 56.06 \% for /i/ and from 64.42 \% to 71.85 \% for /o/, suggesting that frequency-domain representations capture discriminative vowel-related neural patterns more effectively than temporal-domain statistics.

Despite the overall advantage of spectral features, /u/ remained challenging across both representations (F1: 9.79 \% for temporal and 35.29 \% for spectral). This inconsistency may reflect the neurophysiological characteristics of back and rounded vowels, which have been reported to evoke delayed and spatially narrower cortical responses, leading to more diffuse EEG patterns and reduced class separability\cite{Manca2016}. Taken together, these results indicate that spectral features provide a more stable feature space for most vowels, while certain vowels with weaker or temporally shifted responses may require more targeted modeling strategies.

\subsection{Channel-wise Performance Comparison}
As shown in Fig.~\ref{fig:channel_comparisons}, channel reduction affected temporal and spectral representations differently. With temporal features, accuracy generally decreased as the number of EEG channels decreased. For example, /e/ declined from 76.45 \% (127 ch) to 74.55 \% (22 ch), while /i/ dropped from 71.90 \% to 67.68 \% at 64 channels, with a partial recovery to 70.90 \% at 22 channels. ANOVA revealed significant effects of channel count for /e/ ($p$ = 0.031) and /i/ ($p$ = 0.043). In contrast, spectral features remained relatively stable across channel configurations (e.g., /o/: 69.40 \%, 70.00 \%, and 68.82 \%), with no significant differences (all $p$-values \textgreater{} 0.2). To further investigate the influence of electrode location, we compared five region-specific subsets, each comprising 22 channels (Fig.~\ref{fig:region_comparison}). The Broca-focused subset achieved the highest average accuracy, F1-score, and AUC, followed by the temporal subset, whereas occipital and central subsets showed lower performance. Overall, these findings suggest that spectral representations maintain robust vowel detection under channel reduction, while electrode location also influences decoding performance.

\section{CONCLUSION}
We compared temporal and MFCC-based spectral EEG features for whispered-vowel detection under channel reduction. Spectral features generally improved detection and remained stable with fewer electrodes, supporting compact EEG-based speech decoding. Future work should address vowel-dependent imbalance and variability to improve generalization. With reliable speech decoding, advances in voice conversion and expressive speech synthesis may support natural and personalized speech generation\cite{choi2023diffhiervc,cho2025emospherepp}.

\IfFileExists{jabbrv_IEEEtran.bst}{\bibliographystyle{jabbrv_IEEEtran}}{\bibliographystyle{IEEEtran}}
\bibliography{refs}
\end{document}